# Graph Diffusion Generates Biological Pathways Supported by Independent Transcriptomic Evidence

Lennart Benedikt Otte[1], Christer Hogstrand[2], Adil Mardinoglu[3] and Miao Guo[1]

[1]Department of Engineering, King's College London, United Kingdom
[2]Department of Toxicology and Forensic Science, King's College London, United Kingdom
[3]Department of Oral and Craniofacial Sciences, London, United Kingdom

Correspondence: miao.guo@kcl.ac.uk; lennart.b.otte@kcl.ac.uk

**Abstract**

Curated metabolic reconstructions encode established biochemical knowledge but remain incomplete. We develop a graph diffusion framework that generates biological pathway candidates by jointly modeling genes, enzymes and metabolites as well as their interaction connectivity. Using *human* and *Escherichia coli* metabolic reconstructions, we test the capability of 3 competing diffusion models as well as a VAE baseline to construct pathways consistent with transcriptomic co-expression and perturbation evidence. The generated pathways recover biologically coherent entity groups: subsystem purity and gene co-expression are comparable to held-out subgraphs, while proposed links exhibit 1.6–2.3-fold enrichment for propagated co-expression relative to matched random non-edges. Read in context, the same denoiser recovers hidden reactions beyond a degree-based baseline (AUC 0.76) and proposes ranked repairs, mostly missing transport or localisation steps, for 42 dead-end metabolites of Human-GEM. These results establish a computational route to prioritising pathway hypotheses while identifying biochemical wiring.

Biological pathways provide mechanistic representations of how genes, enzymes, reactions and metabolites contribute to cellular function. Curated resources, including MetaCyc, and genome-scale metabolic reconstructions underpin pathway analysis, metabolic engineering and systems-level interpretation of experiments [1–4]. However, their completeness depends on the availability of experimental evidence and expert annotation. Missing reactions, poorly characterised entities and incomplete molecular associations leave substantial gaps in the existing biological pathway representation [5]. For *human-gem* we have identified dead-end metabolites and missing associations (Fig. 2c–e). We find that 7.7% of metabolites are intracellular with no route in or out and 11% of all reactions lack a gene association. These limitations also complicate predictions of perturbation responses: alternative genes and reaction routes can compensate for interventions, while the reliability of flux-based simulations depends on the completeness of the reconstructed network [6, 7].

Identifying missing pathways is therefore important for applications ranging from microbial biosynthesis to disease mechanisms and therapeutic target assessment [8–12]. However, reconstructing biological pathways from experimental observations remains a challenge. Differential gene expression for example indicates changes in molecular activities but does not establish causal relationships. Moreover, disease-associated molecular networks can exhibit distributed responses and compensatory behavior [13, 14]. Undiscovered associations can weaken the effects of drug targets, impede discovery of new drugs or mechanisms and impair fermentation processes. The resulting computational challenge is to generate plausible candidate pathways and mechanisms that are verified against independent transcriptomic co-expression and perturbation evidence.

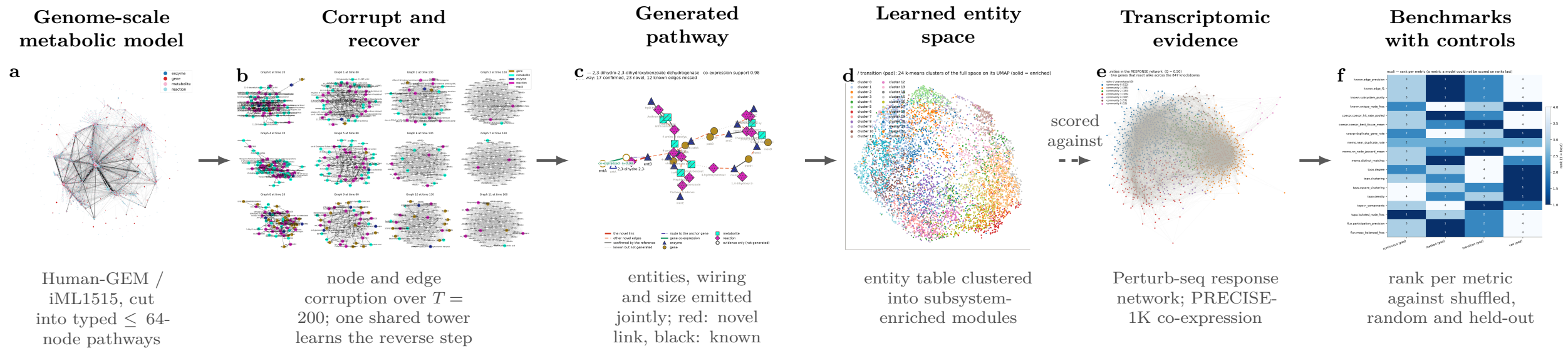

**Figure 1: Overview of the pathway graph diffusion framework for biological pathway generation and evaluation** (a) The global metabolic network (Human-GEM) is cut into typed pathway subgraphs (Figure 2). (b) Node identities and edges are corrupted over $T = 200$ steps and one shared graph tower learns to recover them (Figure 3; shown: absorbing-mask corruption of three training pathways at four times; grey slots are masked). (c) A generated *E. coli* pathway with its entities, wiring and size emitted jointly; black edges exist in the reference, red dashed edges are novel, and the highlighted link is supported by gene co-expression (Figure 5g). (d) The model's own entity embedding space, clustered into subsystem-enriched modules (Figure 4e). (e) Independent transcriptomic evidence—the Perturb-seq response network in human and PRECISE-1K co-expression in *E. coli*—enters only at evaluation time (Figure 2h). (f) Every generated pathway is ranked on every benchmark against shuffled, random and held-out controls (Figure 5, Supplementary Figure 11).

Existing computational approaches address different aspects of this challenge. Rule-based retro synthesis and learned reaction prediction generally operate on molecular transformations or reaction sequences and do not directly solve the problem of generating heterogeneous pathway networks [15–17]. Network inference and knowledge-graph completion can prioritise missing relationships, but many approaches predict individual interactions within a predefined entity set or graph representation [18–21]. Biological pathway generation introduces additional requirements, including compatibility between entity types, variable graph size and coherent connectivity across genes, enzymes, reactions and metabolites. Deep graph generation offers a complementary approach to exploring these structural relationships, although computationally plausible networks do not necessarily represent chemically feasible or experimentally verified mechanisms. [22, 23].

In this study, we developed and investigated a graph diffusion framework for learning biochemical interaction patterns and metabolic pathway features. We generate candidate structures that can be assessed against independent evidence. We represent pathways as graphs comprising genes, enzymes, reactions and metabolites, and systematically compare three diffusion formulations: absorbing-mask, marginal-transition and continuous-embedding diffusion within a shared node-edge architecture. A single-step variational autoencoder (VAE) provides a no-trajectory reference baseline. Using curated metabolic reconstructions from *Escherichia coli* and *human* networks, we assess generated pathways through complementary measures of structural fidelity, biological coherence, candidate-link novelty and biochemical feasibility. Beyond conventional graph reconstruction metrics, we examine whether candidate pathway relationships are supported by independent transcriptomic co-expression and genetic perturbation evidence using appropriate controls. Our results demonstrate that graph diffusion can recover biologically coherent entity groups and prioritise candidate relationships supported by independent evidence. Together, these findings establish a computational framework for evidence-informed biological pathway hypothesis generation and provide insights into the capabilities and limitations of graph diffusion for modeling biological mechanisms. Figure 1 illustrates the overall framework.

# 1 Results

## 1.1 Study design and biological evidence

We construct pathway subgraphs from Human-GEM version 1.19.0 and the *E. coli* iML1515 reconstruction, using constrained 64 node samples per graph (Fig. 2a,b). Genes, enzymes, reactions and metabolites occupy separate node categories, with reaction nodes representing substrate and product participation. Independent evidence comprises PRECISE-1K co-expression for *E. coli*, human co-expression from GeneFriends and CRISPRi Perturb-seq transcriptional responses in K562 and RPE1 cells (Fig. 2f–i). The aim is to investigate whether a diffusion model learns new associations within a multi-omics network that have independent support, in this case perturbation and co-expression.

Across eight model–organism combinations, we generated 96 pathways for each configuration and evaluated them against shuffled, random and held-out subgraphs using the benchmark suite detailed in Methods. The vocab size is significanly larger than standard diffusion tasks such as molecular generation (6,472 for *E. Coli* and 25,346 for *human-gem*) We find that performance varies across model type and organism, reflecting differences between the two reconstructions (vocabulary size, graph-size distribution and evidence coverage) as well as distinct strengths and weaknesses of the diffusion formulations. Where results for a model–organism are not presented in the main text they will be shown in the supplementary material provided.

## 1.2 Diffusion recovers pathway composition but differs in connectivity

The models generate entity identities and connectivity jointly, while predicted padding controls the number of occupied positions within a 64-node maximum (Fig. 3). In *E. coli*, the absorbing-mask model generates 58.1 nodes on average compared with 62.8 in held-out subgraphs. Human subgraphs have a bimodal size distribution (most reach the 64-node maximum, a minority contain fewer than ten nodes); the human absorbing-mask and marginal-transition models both generate 57.1 nodes on average compared with 56.7, the former with about 10% of graphs at 32 nodes or fewer, as in the data (Methods 3.6). Generated node-type proportions largely follow the reference distribution, the human absorbing-mask model over-generating metabolites (Fig. 3d).

The choice of diffusion process influences graph topology. Absorbing-mask generation produces sparse, fragmented graphs, averaging 55.8 edges and 5.8 connected components in *E. coli*, compared with 74.8 edges and one component in the held-out reference. The marginal-transition model is denser than the reference (density 0.050 versus 0.042; mean degree 2.85 versus 2.38) but the most connected (52% of graphs form a single component, against 5% for absorbing mask), while the continuous model produces 65.8 edges in 2.7 components on average. In human, the marginal-transition model reproduces the reference density most closely (0.096 versus 0.100). Differences also emerge in higher-order connectivity: every model underestimates square clustering, which reflects four-cycle closure in biological pathway graphs (*E. coli* 0.008–0.030 versus 0.056; human 0.021–0.159 versus 0.207; Fig. 4a–d). These findings indicate that reproducing biological entity composition does not ensure accurate biochemical connectivity.

To assess whether generated pathways reproduce training examples, we quantified their similarity to the nearest training subgraphs. Across the diffusion models, nearest-training-graph node Jaccard similarity ranges from 0.21 to 0.42 (Supplementary Table 4). No generated graph meets the near-duplicate criterion. Together, these findings demonstrate that graph diffusion can recover aspects of biological pathway composition while generating structurally distinct candidate networks, although accurate reconstruction of biochemical connectivity remains challenging.

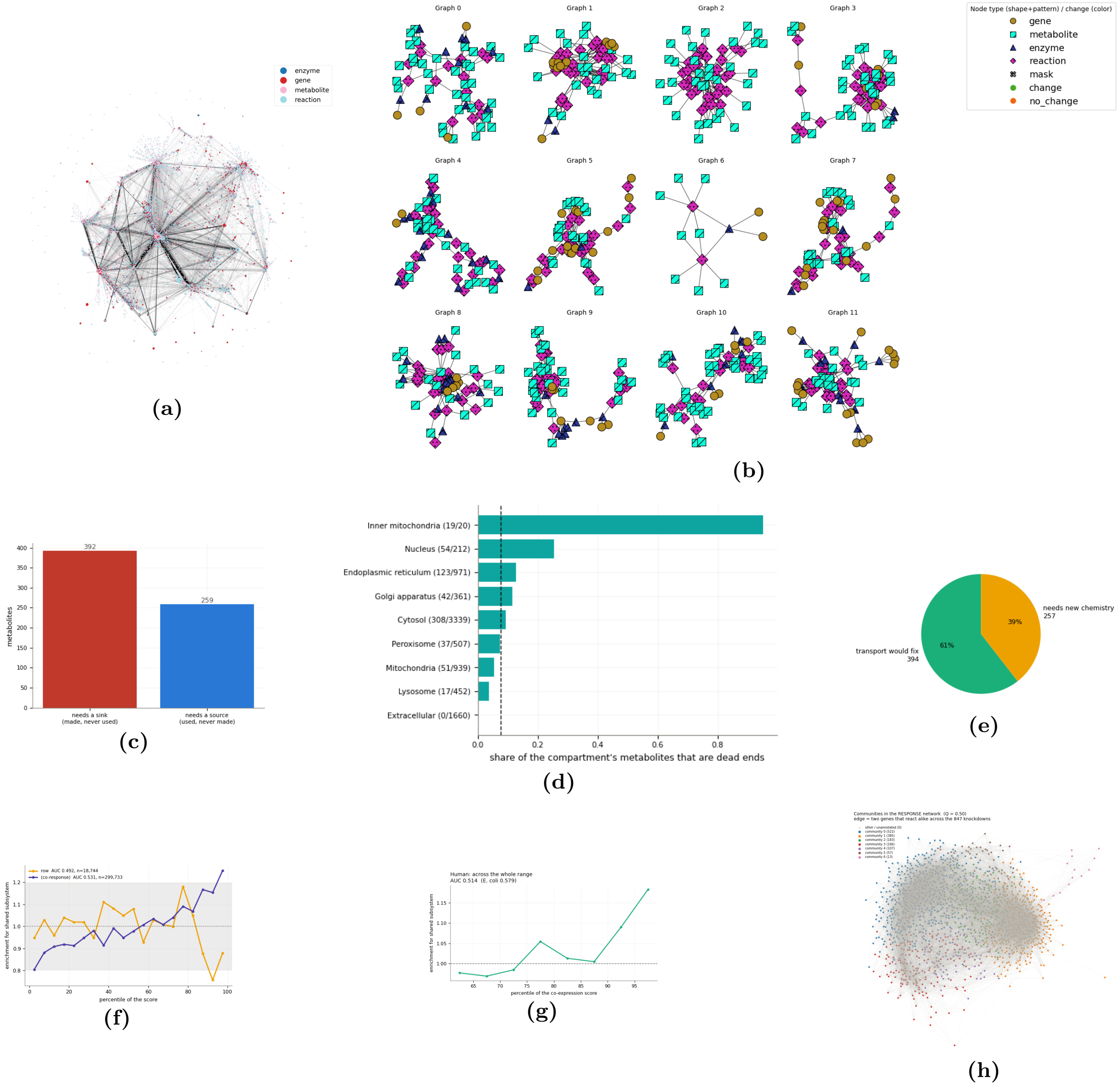

**Figure 2: Curated metabolic networks with knowledge gaps, and the biological evidence.** (a) The global Human-GEM network with reactions as nodes (enzyme, gene, metabolite and reaction nodes coloured); edges are participation relations, so no hyperedges are needed. (b) Twelve training fragments cut from within subsystems by the BFS + DFS $k$-hop sampler (3.8), at most 64 nodes each; circle gene, square metabolite, triangle enzyme, diamond reaction. (c) Dead-end metabolites in Human-GEM split into those that are made but never consumed (392, need a sink) and those consumed but never made (259, need a source). (d) Share of each compartment's metabolites that are dead ends: the inner mitochondrial membrane (19 of 20) and nucleus (54 of 212) are far above the model-wide rate (dashed). (e) What would close the gap: 61% of dead ends were classified as transport-related gaps and 39% as requiring other missing reaction associations; neither classification alone establishes new chemistry. (f) Enrichment for a shared subsystem along the two Perturb-seq axes: row (shared knockdown consequences, AUC 0.492) and column (co-response, AUC 0.531); only the column axis rises with the score. (g) The same reading for human co-expression: enrichment rises only in the top percentiles (AUC 0.514; *E. coli* 0.579), so co-expression is a weak but real signal of pathway membership. (h) The Perturb-seq response network (edges join genes that react alike across 847 knockdowns), with its seven communities; it is the evidence network against which generated human pathways are scored (Figure 5a,b).

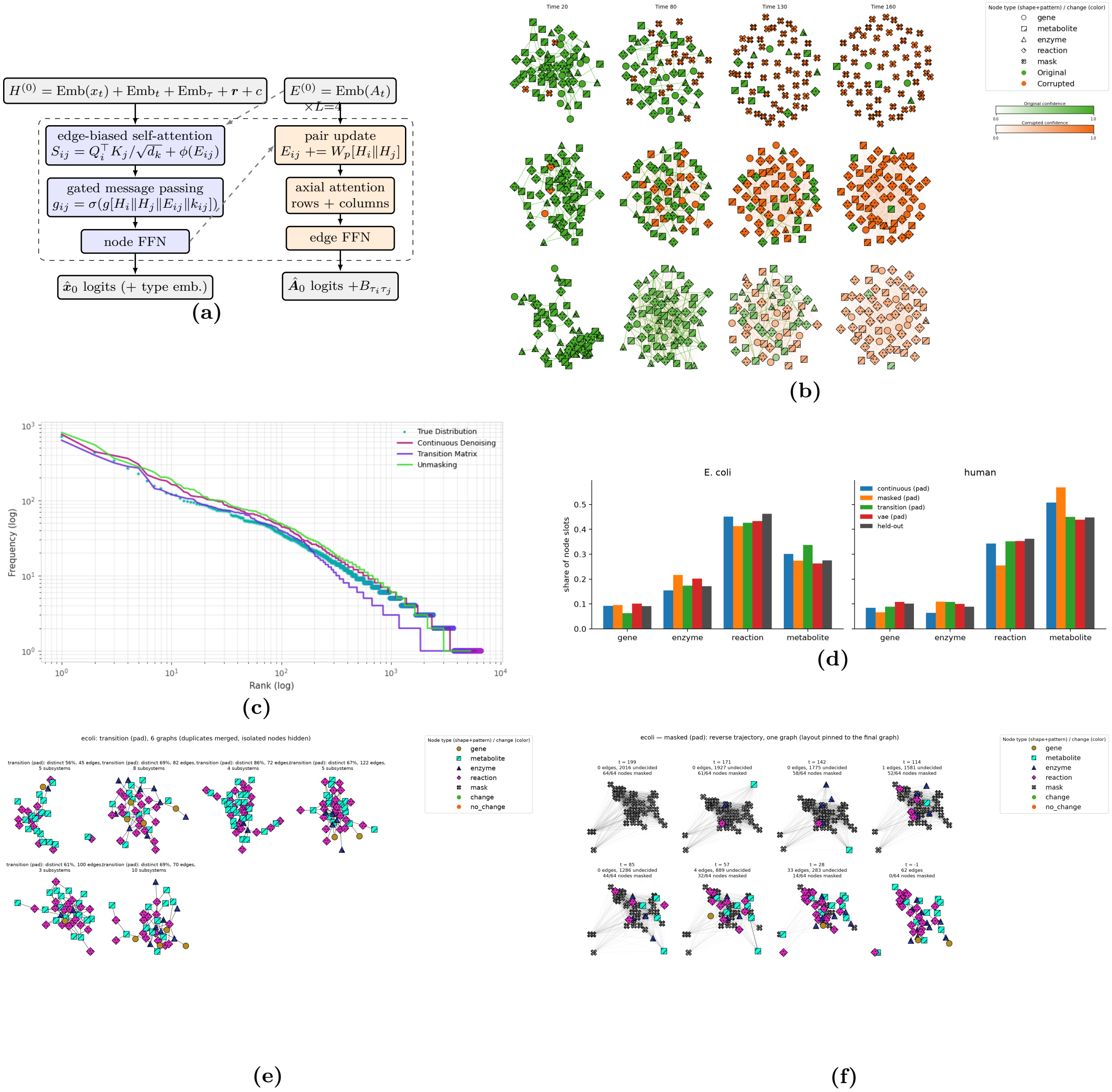

**Figure 3: Architecture and generative process of graph diffusion models.** (a) One block of the interleaved tower shared by every model (3.4): a node stream (blue) and an edge stream (orange) exchange state at every depth; types enter as an embedding on the nodes and as the pair prior $B_{\tau_i \tau_j}$ on the edge logits. (b) The three corruption processes on one pathway at $t = 20, 80, 130, 160$ (columns): absorbing mask (top), marginal transition (middle) and continuous (bottom); green slots still hold their original entity, orange slots are corrupted, and colour intensity gives the model's confidence in the slot. (c) Rank–frequency distribution of entity tokens over generated node slots against the true training distribution (*E. coli*, log–log): the generated vocabularies follow the heavy-tailed data distribution, the marginal-transition model under-using rare entities beyond rank $\sim$1,000. (d) Type composition of the generated node slots per arm against held-out real subgraphs in both organisms: in *E. coli* every arm stays within six percentage points of the reference proportions; in human the absorbing-mask arm over-generates metabolites (57% against 45%) at the expense of reactions (26% against 36%), and the continuous arm over-generates metabolites (51%). (e) Marginal-transition samples (*E. coli*); each title gives the share of distinct entities, edge count and subsystems touched (held-out subgraphs, all arms and both organisms: Supplementary Figure 5). (f) One absorbing-mask reverse trajectory ($t$ decreasing, layout pinned to the final graph): crosses are still-masked slots, dotted edges undecided; entities are committed in confidence order and the wiring is drawn around them (transition and continuous trajectories: Supplementary Figure 6).

## 1.3 Learned representations recover functionally related entities

The shared architecture learns biological entity embeddings through pathway denoising without sequence or molecular-structure inputs. Clustering the embeddings into 24 groups reveals significant subsystem enrichment in all 24 clusters for every diffusion variant in both organisms (23 of 24 for the *E. coli* VAE), whereas random and shuffled embeddings yield none (Fig. 4e–i). Representative *E. coli* groups bring together components of glycerophospholipid and membrane lipid metabolism, murein biosynthesis and recycling, nucleotide salvage and the citric acid cycle, indicating that the learned representations capture biologically meaningful functional associations (Supplementary Table 12). Similarly, human embeddings separate steroid and glycosphingolipid metabolism, fatty acid oxidation, glycan (keratan sulfate and blood group) biosynthesis and protein assembly with aminoacyl-tRNA biosynthesis.

Density and wiring vary across model architectures . The absorbing mask model tends to underestimate density while other models match the density. In human, the median within-cluster edge density of the diffusion models is only 0.30–0.58 times that of random entity sets; in *E. coli*, clusters of the marginal-transition (3.7-fold), continuous (3.4-fold) and VAE (4.7-fold) embeddings are densely wired, whereas those of the absorbing-mask model are not (0.39-fold) and generated entity sets are no more compact in the learned space than training pathways (marginal transition, *E. coli*: 0.83 of the random distance for both). The generation dynamics explain how the same coherent vocabulary yields different wiring (Supplementary Figure 12). The absorbing-mask model reveals entities at a steady, schedule-set rate (none before $t \approx 183$; masked share 0.75 at $t = 100$ and 0.44 at $t = 50$), revises them only by remasking—447 of 448 remasked slots returned as a different entity—and commits most edges late (edge churn peaking at $t \approx 64$). Its graphs are therefore under-wired (density 0.037 against 0.042 in *E. coli*, 0.038 against 0.100 in human) but precise where wired (edge precision 0.52 in *E. coli*; 3% type-incompatible edges). The marginal-transition model rewrites nearly every slot at its first step (node churn 1.00), settles within about 50 steps, keeps density near the data throughout and wires human pathways most accurately (density 0.096, edge precision 0.32). The continuous model’s predicted entities settle early and its predicted edges barely change, giving realistic human density (0.064) around the wrong entities (edge precision 0.16; 16–53% type-incompatible edges). Transcriptomic evidence tracks membership rather than wiring: the absorbing-mask and marginal-transition models group co-expressed genes as often as real pathways do (pooled hit rate 0.294 and 0.290 against 0.293), whereas at the edge level in *E. coli* every model’s links carry propagated co-expression support less often than held-out edges (0.10–0.14 against 0.19, cofactors excluded), and the least accurately wired continuous model scores among the highest edge-level co-expression AUCs (0.81 against 0.77). Graph diffusion thus learns functional associations among entities more consistently than their biochemical interactions, consistent with Section 1.2, and expression data can confirm which genes belong together but cannot by itself separate correct from merely plausible wiring.

## 1.4 Independent evidence supports entity selection more than wiring

In *E. coli*, subsystem purity reaches 0.46 for both the absorbing-mask and the marginal-transition model, compared with 0.44 for held-out subgraphs (Supplementary Table 4). Subsystem purity of a graph $G$ is the share of its entities’ subsystem memberships that fall in its most common subsystem, $\mathrm{purity}(G) = \max_s \sum_{i \in \mathcal{V}_G} \nVdash[s \in S(x_i)] / \sum_{i \in \mathcal{V}_G} |S(x_i)|$, where $\mathcal{V}_G$ are the non-padding slots of $G$, $x_i$ the entity in slot $i$ and $S(x_i)$ its annotated subsystems; we report the mean over graphs. The pooled co-expression hit rate for gene pairs grouped by the absorbing-mask (0.294) and marginal-transition (0.290) models matches that of held-out pathways (0.293), against 0.106 for the VAE; in the single best condition the marginal-transition model exceeds held-out pathways (0.463 versus 0.387; Fig. 5c). On the human lung co-expression network, genes of pathways generated by the absorbing-mask model are co-expressed in 11% of pairs, between random gene sets (0%) and training pathways (19%; Fig. 5h–j). These values indicate biologically coherent grouping under this benchmark, but do not necessarily establish direct functional interactions. In human, gene pairs grouped by the absorbing-mask model show a Perturb-seq co-response close to that of held-out subgraphs (pooled Cohen's $d$ 0.30 versus 0.31 on the column axis), ahead of the marginal-transition (0.17) and continuous (0.05) models and the VAE ($-0.01$; Fig. 5a,b).

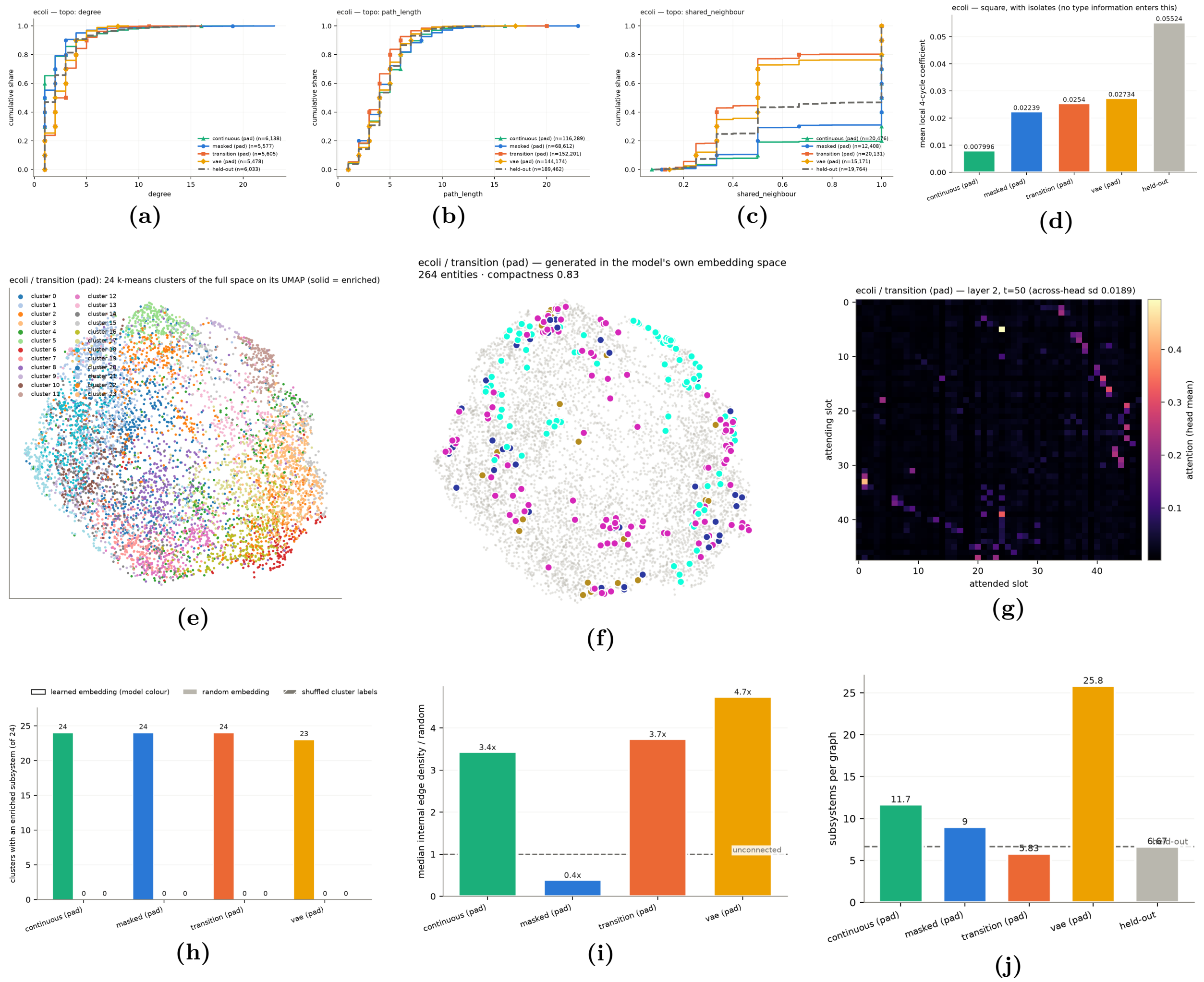

**Figure 4: Graph properties and the learned entity space (*E. coli*; human: Supplementary Figure 7).** (a–c) Cumulative distributions of node degree, shortest-path length and shared-neighbour ratio over all generated graphs per arm against held-out (dashed): the marginal-transition and VAE arms over-connect (mean degree 2.85 and 2.58 against 2.38), the absorbing-mask and continuous arms under-connect (1.91 and 2.06); mean path lengths are 4.0–4.4 against 4.5. (d) Square clustering (four-cycle closure, the closure a bipartite pathway graph does exhibit) recomputed from the adjacency alone: every arm under-closes, from 0.008 (continuous) to 0.030 (VAE), against 0.056 held-out. (e) UMAP of the marginal-transition model's entity table (6,472 entities) coloured by its 24 clusters. (f) The entities used by the generated pathways placed in the same space; their within-pathway compactness is 0.83 of the random distance, as for training pathways (0.83). (g) Slot-to-slot attention of the transition tower at layer 2 for one graph: attention concentrates on a few entity pairs rather than on the drawn edges. (h) Number of clusters (of 24) with a significantly enriched subsystem (hypergeometric test, Benjamini–Hochberg $q < 0.05$) per arm (coloured), against two baselines clustered and tested identically: a random embedding of the same size (light grey) and the learned clusters with shuffled labels (hatched). The learned embeddings give 24 enriched clusters for every diffusion arm and 23 for the VAE; both baselines give none. (i) Median internal edge density of those clusters relative to random entity sets: the marginal-transition ($3.7\times$), continuous ($3.4\times$) and VAE ($4.7\times$) clusters are wired, the absorbing-mask clusters are not ($0.39\times$). (j) Subsystems touched per drawn graph against held-out (6.7): the marginal-transition (5.8) and absorbing-mask (9.0) arms stay close to it, the continuous arm spreads over 11.7 and the VAE over 25.8.

Connectivity remains the principal limitation. Precision against known reference edges peaks at 0.521 for the absorbing-mask model in *E. coli* and 0.318 for the marginal-transition model in human (Supplementary Table 4). Because the sampled training and held-out subgraphs overlap extensively within the source networks, these values principally measure fidelity to the reference reconstruction, not discovery of independent biology. In *E. coli*, 54% of the metabolite–reaction links drawn by the absorbing-mask model are real substrate or product participations in the iML1515 stoichiometric matrix (participation precision). These assessments are defined relative to existing stoichiometric annotations; they do not verify genuinely new reactions.

We further test whether candidate links absent from the reference are enriched for external transcriptomic support. Currency metabolites and common cofactors (water, protons, phosphate, nucleotide energy carriers, redox cofactors, coenzyme A and inorganic ions) are excluded from this test, both as link endpoints and as steps of a support route, because they place almost any two entities within two hops (Methods 3.10). For the absorbing-mask model in *E. coli*, 5.0% of 1,988 proposed links meet the propagated co-expression criterion, compared with 2.4% of matched random non-edges (2.1-fold enrichment). Across diffusion variants, enrichment is 1.6–2.1-fold in *E. coli*, where the VAE reaches only 1.1-fold, and 1.9–2.3-fold in human (Fig. 5e–g). The best-supported *E. coli* links join genes of known operons and functional units, such as enterobactin biosynthesis (*entA–entB*) and maltodextrin utilisation (*malP–malQ*) (Supplementary Figure 9), whereas the top human links run through a small set of co-expressed, liver-enriched genes of xenobiotic and eicosanoid metabolism (*CYP2E1*, *CYP3A4*, *CYP2C9*, *AKR1C4*) and connect cytochrome P450 genes, enzymes and reactions (Fig. 6a). In human the VAE also reaches 2.0-fold, so there the control separates generated links from random non-edges but not diffusion from one-shot generation. This is evidence of statistical prioritisation, not direct experimental confirmation of a novel biochemical reaction.

## 1.5 Diffusion formulations exhibit organism-dependent performance and failure modes

The discrete corruption processes generally achieve greater edge precision than continuous diffusion or the VAE, but their rankings change between organisms (Supplementary Figure 11): the absorbing-mask model ranks first in *E. coli* (mean rank 2.14 of 4), while the marginal-transition and continuous models share first place in human (2.10).

## 1.6 In-context link prediction proposes repairs for dead-end metabolites

We next asked whether the models can propose connections for the 651 dead-end metabolites of Human-GEM (Fig. 2c–e). Because node and edge noise levels were drawn independently in training, the denoiser can instead be read in context: we mask every edge of a metabolite in a real subgraph and score each reaction of that subgraph. Masking a metabolite's edges leaves its true reactions one participant short, a cue that a degree-deficit heuristic alone exploits (AUC 0.71 on held-out subgraphs). We therefore calibrated the probe with this cue removed, deleting one real edge from every other reaction of the subgraph: the probe still recovers the hidden reaction with AUC 0.76 (95% interval 0.75–0.78; 0.84 without the control) and ranks it first in 39% of cases, against 13% by chance, while the heuristic falls below chance. For hidden edges that occur in no training graph, where the heuristic is misleading (AUC 0.41), the probe reaches 0.82 (0.76–0.87, $n = 139$; Fig. 6b).

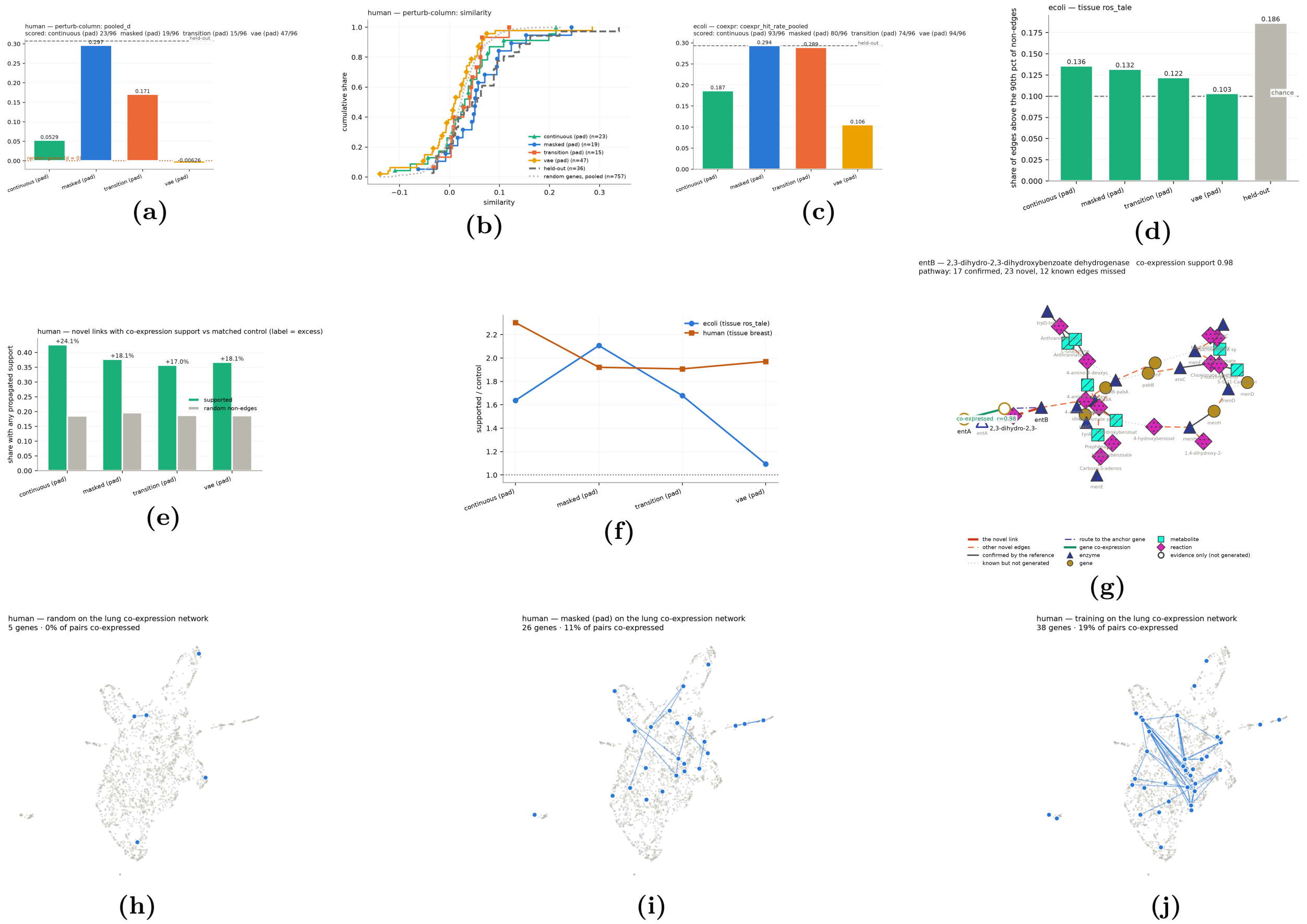

**Figure 5: Validation against experimental evidence and the reference network.** (a) Perturb-seq, column axis (human): pooled Cohen's $d$ of the co-response of gene pairs drawn into one generated graph against unrelated pairs; held-out real subgraphs reach 0.31, the absorbing-mask arm 0.30, the marginal-transition arm 0.17, the continuous arm 0.05 and the VAE $-0.01$. (b) The underlying cumulative distributions of pair co-response per arm against held-out (dashed) and pooled random genes (dotted). (c) Co-expression hit rate of gene pairs drawn together, pooled over PRECISE-1K conditions (*E. coli*): the absorbing-mask (0.294) and marginal-transition (0.290) arms match held-out (0.293); the VAE reaches 0.106. (d) Share of drawn edges whose endpoints have propagated co-expression support (*E. coli*): every arm (0.10–0.14) is below held-out (0.19); cofactors excluded. (e) Cumulative distribution of propagated co-expression support over all novel links (human, breast tissue) against the pooled random non-edge control (dotted). (f) Supported novel links relative to matched random non-edges, per arm and organism: 1.6–2.1$\times$ for the diffusion arms and 1.1$\times$ for the VAE in *E. coli*; 1.9–2.3$\times$ in human, where the VAE also reaches 2.0$\times$ (cofactors excluded). (g) One *E. coli* evidence chain from the absorbing-mask arm: the novel link (red) between the enterobactin-biosynthesis enzyme EntB and the 2,3-dihydro-2,3-dihydroxybenzoate dehydrogenase reaction is supported by the co-expression of *entA* and *entB* ($r = 0.98$, green) routed through the generated graph; solid black edges are confirmed by the reference (17), red dashed edges are novel (23) and dotted edges are reference edges between these nodes that were not generated (12). (h–j) Genes of six pathways each placed on the human lung co-expression network (UMAP of the network; grey: all genes; lines: co-expressed pairs among the placed genes): (h) random gene sets, 5 genes, none of the pairs co-expressed; (i) pathways generated by the absorbing-mask model, 26 genes, 11% of pairs co-expressed; (j) training pathways, 38 genes, 19% of pairs co-expressed. Human and remaining panels: Supplementary Figure 8.

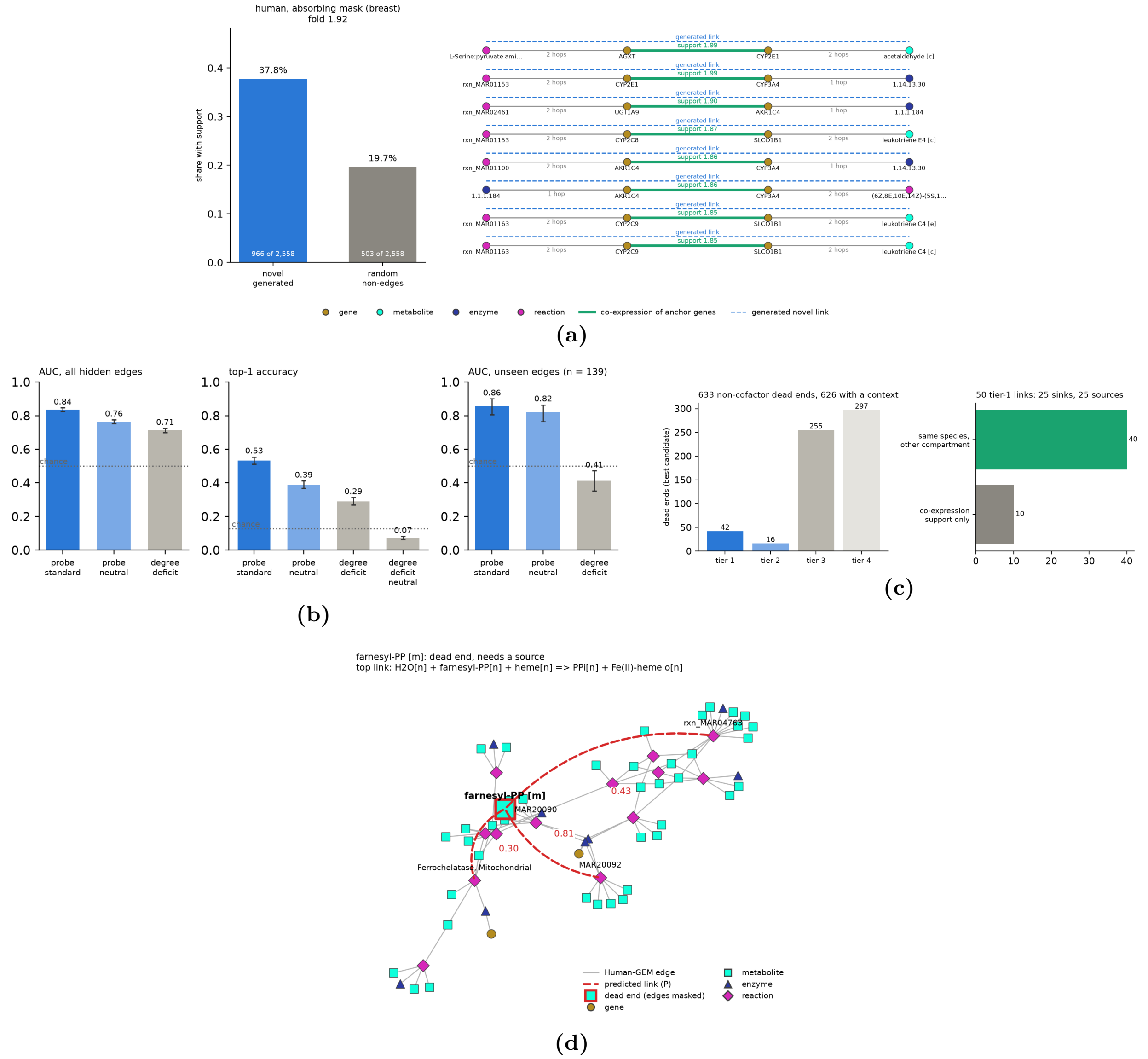

**Figure 6: From supported novel links to curation hypotheses for dead-end metabolites.** (a) The eight best-supported novel links of the human absorbing-mask model (breast tissue; cofactors excluded). Left: share of its 2,558 novel links with propagated co-expression support (37.8%) against matched random non-edges (19.7%). Right: each link drawn as the route from one endpoint to an anchor gene, the co-expression between the two anchor genes (green; support score) and the route to the other endpoint, with hop counts; metabolite compartments in brackets. The top links run through co-expressed, liver-enriched genes of xenobiotic, steroid and eicosanoid metabolism (*CYP2E1*, *CYP3A4*, *CYP2C8/CYP2C9*, *AKR1C4*, *UGT1A9*, *SLCO1B1*) and connect leukotriene C4 and E4 to cytochrome P450 reactions. All models and both organisms, including the *E. coli* operon-level links: Supplementary Figure 9. (b) Calibration of in-context link prediction on held-out human subgraphs (3,000 metabolites, 945 graphs; bars: 95% cluster-bootstrap intervals): AUC of the true reactions against the subgraph's other reactions, top-1 accuracy, and AUC for the 139 hidden edges that occur in no training graph. Standard: only the metabolite's edges masked; neutral: one real edge also deleted from every other reaction, so all candidates are one participant short; degree deficit: a baseline that scores reactions only by their missing participants. (c) Hypotheses for the 633 non-cofactor dead ends of Human-GEM v1.19.0 (Figure 2c–e): best candidate per dead end by tier (Methods) and the 50 tier-1 links by kind. (d) Mitochondrial farnesyl diphosphate, consumed by COX10 heme O synthase but neither produced nor imported, with its edges masked: the model links it to the same COX10 reaction annotated in the nucleus ($P = 0.82$, 14 subgraphs) and to mitochondrial ferrochelatase and protoporphyrinogen oxidase, implicating a missing mitochondrial import. Grey: Human-GEM edges; red dashed: predicted links. Further examples: Supplementary Figure 10 and Table 11.

Applied to all 3,990 subgraphs containing a dead end, the model scored 16,155 candidate links for 610 non-cofactor dead ends; 42 dead ends received a tier-1 hypothesis (Fig. 6c; Supplementary Table 11). High-probability links connect a dead end to a reaction that carries the same species in another compartment four times as often as low-probability links (7.8% against 1.9%), and 40 of the 50 tier-1 links are of this kind, pointing to missing transport or mislocalised reactions. For mitochondrial farnesyl diphosphate, consumed by heme O synthase (COX10) but never produced or imported, the model proposes the same reaction annotated in the nucleus and the mitochondrial heme-synthesis enzymes, implicating a missing mitochondrial import (Fig. 6d). Co-expression support did not separate the model's preferred links from its other candidates in the same subgraphs (64% against 69% supported; random reactions 51%), so these remain ranked curation targets rather than evidence-backed reactions.

# 2 Discussion

Graph diffusion learns biological pathway associations across two metabolic reconstructions. Generated pathways contain functionally coherent entities, proposed links are enriched for independent co-expression relative to matched controls, and the same denoiser, used in context, proposes concrete repairs for gaps in a curated reconstruction. Throughout, we keep statistical support distinct from mechanistic validation. Using a shared network isolates the effect of the generative process. All four generators share one denoising network and were trained with the same data, vocabulary and step budget, and each can emit padding to generate graphs below the 64-node maximum. Differences in the generated networks can therefore be attributed to the generative process rather than to capacity or architecture. Varying only the diffusion process and using a Graph VAE baseline shows that iterative refinement is required to recover pathway content.The two discrete diffusion models condition each decision on decisions already made and recover reference edges at 5 to 100 times the rate of the autoencoder (edge precision 0.52 and 0.22 in *E. coli*, 0.16 and 0.32 in human, against 0.006 and 0.026). The autoencoder is not deficient across the board: its density is close to the data and it violates type compatibility less often than any diffusion model (0.03–0.1% of edges, against 3–17% for discrete and 16–53% for continuous diffusion; Supplementary Table 9). It learns the grammar of a metabolic network—which entity types connect, and how densely—but not its content, which specific entities co-occur. With network and budget shared, this gap points to iterative, mutually conditioned decoding rather than capacity as what carries pathway-level information. Each of the generative process carries a characteristic bias. We interpret the differences between the diffusion models as following from how each process commits to discrete choices; these are hypotheses consistent with the statistics, not results of ablation.

Absorbing-state diffusion: early commitment favours content over connectivity Positions are revealed in order of confidence and rarely revised, so each decision is conditioned on a growing, confident core. This gave the highest edge precision (0.52) and held-out-level purity (0.46 against 0.44) in *E. coli*, and a near-held-out perturbation co-response in human ($d = 0.30$ against 0.31). The same mechanism plausibly causes its sparse, fragmented graphs (mean degree 1.9 against 2.4 in *E. coli*): about 95% of node pairs are non-adjacent, so “no edge” is almost always the most confident prediction and is committed early. Confidence ranking also lets one entity be revealed at several positions (63–72% of positions distinct).

**Marginal-transition diffusion: revisable positions calibrate structure but permit repeats** Every position always holds a real entity and stays revisable. A prior matched to the data density and late correction of edges plausibly explain its calibrated structure, the best overall result in human (edge precision 0.32, density 0.096 against 0.100, 84% of graphs connected). Revisability does not prevent repetition (70% of positions distinct), since the frequency-based prior favours common entities. Training with padding lowered its *E. coli* edge precision (0.22 against 0.67 without padding), for reasons we have not established.

**Continuous diffusion: deferred commitment blurs entity identity** Working on embeddings and a real-valued adjacency, the model captures overall shape (88% of human graphs connected) and repeats few entities, but recovers the least content among the diffusion models (edge precision 0.05 and 0.16). Committing to entities only at the final rounding step plausibly maps nearby embeddings to related but incorrect entities.

**One-shot decoding: grammar without content** A single 64-dimensional latent cannot specify which 64 entities co-occur, and independently drawn positions cannot be coordinated as iterative refinement does. The type-pair term on edges makes type compatibility easy to learn; independent edge draws leave the graphs uniformly mixed rather than modular.

## 2.1 From generated pathways to curation hypotheses

The dead-end analysis shows both the limits and the use of an unconditionally trained denoiser. Pinning a metabolite into an otherwise empty graph does not steer generation, and isolated metabolite–reaction pairs are scored at chance; given its real pathway context, the same model recovers hidden edges beyond a degree-deficit baseline (AUC 0.76 with the degree cue removed), including edges absent from all training graphs (AUC 0.82), although only retraining with held-out subsystems would establish generalisation to unseen chemistry. Its proposals for Human-GEM dead ends are dominated by localisation gaps—a species and its chemistry present in another compartment, with a transport or relocalisation step missing—which is the class of correction curators most often make. These are ranked hypotheses for curation, not confirmed reactions: no later Human-GEM release resolves these dead ends, and co-expression did not separate the model's preferred links from its other candidates in the same subgraphs.

## 2.2 Implications and limitations

The biases are complementary: absorbing-state diffusion where content precision matters, as in *E. coli*; marginal-transition diffusion where structure and size realism matter, as in human. A hybrid that commits node identities early but keeps edges revisable could combine both. All results come from one training seed and 96 samples per model, so small rank differences are within sampling variation. The proposed mechanisms make testable predictions: deferring absorbing-state edge reveals until both endpoints are committed should raise density without lowering precision; repeated entities in marginal-transition samples should concentrate among the most frequent tokens; top-$k$ decoding of continuous embeddings should raise edge precision; and size-conditioned training should remove the need for sampling-time padding control.

# 3 Methods

## 3.1 Curated network and experimental datasets

The graph corpus was derived from Human-GEM version 1.19.0 [2] and the *E. coli* K-12 MG1655 reconstruction iML1515 [3]. Human-GEM contains 12,972 annotated reactions in the supplied analysis; iML1515 contains 2,712 reactions, 1,877 metabolites and 1,516 genes. We describe 651 dead-end metabolite instances in Human-GEM (392 without consuming reactions and 259 without producing reactions). The further division into transport-related versus other missing reactions is an analysis of reconstruction gaps rather than evidence that a new biochemical transformation exists.

For independent assessment, PRECISE-1K provides 1,035 *E. coli* RNA-seq samples and derived pooled or condition-specific co-expression [24]. Human transcriptomic evidence is drawn from the Human Protein Atlas [25] and GeneFriends co-expression relationships estimated from publicly archived RNA-seq experiments [26, 27]. CRISPRi Perturb-seq data comprise a genome-wide K562 screen and an essential-gene-focused RPE1 screen [28]. Similarity between rows of the perturbation-response matrix assesses shared downstream consequences of different gene knockdowns; similarity between columns assesses co-response across knockdowns. These measures use the same underlying data and are complementary, not statistically independent.

Biological entities were linked between reconstructions and external measurements using Ensembl gene identifiers [29], enzyme classifications and chemical cross-references where applicable. The mapping coverage, handling of ambiguous identifiers and treatment of compartment-specific metabolites should be made explicit in the final reproducibility record. External co-expression and perturbation data are not used to train the unconditional models reported here.

## 3.2 Relation to existing diffusion formulations

Graph diffusion extends denoising generative modelling, initially established in continuous domains such as imaging, to structured, non-sequential objects [30, 31]. Score-based diffusion describes a reverse generative process in terms of estimated probability gradients, while deterministic diffusion sampling provides an alternative to stochastic reverse trajectories [32, 33]. Related denoising approaches have also been explored for token sequences and graph-structured data [22, 34, 35]. In discrete spaces, absorbing states and categorical transitions provide alternatives to continuous perturbation, including graph-specific marginal transition processes [23, 36]. We compare three such corruptions under a shared node–edge architecture rather than claiming a new diffusion formalism.

## 3.3 Typed graph diffusion model

**Pathway graphs.** A biological pathway is a typed, undirected graph $G = (\boldsymbol{x}, \boldsymbol{A})$ over $N = 64$ node slots. Each slot carries an entity token $x_i \in \mathcal{V} = \{1, \ldots, K\}$ drawn from a vocabulary of genes, enzymes, reactions and metabolites, and $\boldsymbol{A} \in \{0, 1\}^{N \times N}$ is a symmetric adjacency with zero diagonal. A validity mask $\boldsymbol{m} \in \{0, 1\}^N$ marks real slots, so graphs of different sizes share one padded tensor shape. Each token has a deterministic type $\tau : \mathcal{V} \to \mathcal{T}$, and pathway biology constrains which types may be adjacent through a relation $\mathcal{R} \subseteq \mathcal{T} \times \mathcal{T}$ (gene–enzyme, enzyme–reaction, reaction–metabolite; Human-GEM additionally links genes to reactions and enzymes within complexes, so gene–reaction and enzyme–enzyme pairs are legal there):

$$A_{ij} = 1 \implies \big(\tau(x_i), \tau(x_j)\big) \in \mathcal{R}. \tag{1}$$

The objective is to learn $p_\theta(\boldsymbol{x}, \boldsymbol{A} \mid c)$ from a corpus of curated pathways and sample novel graphs from it, where $c$ is an optional biological context (3.7); $c = \varnothing$ recovers the unconditional model used for every result in this paper. Node identities and topology are generated *jointly*: which entities appear and how they connect are mutually determining, so the model predicts both streams at every step. Node slots carry no canonical order, so every diffusion training batch is relabelled with a fresh random permutation (the VAE reference instead uses a canonical order; 3.5) and each slot receives a fixed random tag $\boldsymbol{r}_i \sim \mathcal{N}(\mathbf{0}, I_{d_r})$, drawn once per graph and held constant across a sampling trajectory, in place of a positional embedding.

## 3.4 The interleaved graph tower

All variants share one stack of $L = 4$ blocks operating on a node state $H \in \mathbb{R}^{N \times d}$ and an edge state $E \in \mathbb{R}^{N \times N \times d}$, $d = 128$ (Figure 3a). Only the front-end that produces $(H^{(0)}, E^{(0)})$ is variant-specific. Each block applies, in order, edge-biased node self-attention, gated message passing from edges to nodes, a node FFN, a pair update injecting the fresh node states into the edges, axial (row and column) attention over the edge state and an edge FFN:

$$S_{ij} = \tfrac{1}{\sqrt{d_k}} Q_i^\top K_j + \phi(E_{ij}), \tag{2}$$

$$H \leftarrow \mathrm{LN}\big(H + W_o\, \mathrm{softmax}(S)\, V\big), \tag{3}$$

$$g_{ij} = \sigma\big(g([H_i \| H_j \| E_{ij} \| k_{ij}])\big), \tag{4}$$

$$H \leftarrow \mathrm{LN}\big(H + W_m \textstyle\sum_j g_{ij} \odot W_v H_j\big), \tag{5}$$

$$H \leftarrow \mathrm{LN}\big(H + \mathrm{FFN}(H)\big), \tag{6}$$

$$E_{ij} \leftarrow \mathrm{LN}\big(E_{ij} + W_p [H_i \| H_j]\big), \tag{7}$$

$$E \leftarrow \mathrm{LN}\big(E + \mathrm{Attn}_{\mathrm{row}}(E) + \mathrm{Attn}_{\mathrm{col}}(E)\big), \tag{8}$$

$$E \leftarrow \mathrm{LN}\big(E + \mathrm{FFN}(E)\big). \tag{9}$$

Here $\phi$ is a zero-initialised per-head linear map turning the edge state into an additive attention bias, $k_{ij}$ indicates whether edge $ij$ is observed and $\sigma$ is the logistic function. Information therefore flows node $\rightarrow$ edge and edge $\rightarrow$ node at every depth. The final edge state is symmetrised, and diffusion time enters both streams through a sinusoidal embedding. The node front-end sums every channel before the block stack,

$$H_i^{(0)} = \mathrm{Emb}(x_{t,i}) + \mathrm{Emb}_t(t) + \mathrm{Emb}_\tau(\tau_i) + \boldsymbol{r}_i + c, \tag{10}$$

so the entity representation $\mathrm{Emb}(\cdot)$ is learned from the token identity and the denoising task alone—no model reads sequence or structure—which is what makes the embedding space of 1.3 a result rather than an input.

## 3.5 Three corruption processes and a graph VAE reference

A fixed forward process $q(\cdot_t \mid \cdot_0)$ corrupts a clean graph over $t = 0, \ldots, T - 1$ ($T = 200$, cosine schedule $\bar{\alpha}_t$) towards an uninformative prior; the tower is trained to predict $\boldsymbol{x}_0$ and $\boldsymbol{A}_0$; generation runs the inversion from the prior. The variants differ only in what state is corrupted and how (Figure 3b; Supplementary Table 1).

**A: absorbing mask.** The vocabulary is augmented with an absorbing state $\text{\scriptsize M}$ and each token (and each edge, over $\{0, 1, \text{\scriptsize M}\}$) is replaced by it independently, $q(x_t \mid x_0) = \mathrm{Cat}\big(\bar{\alpha}_t \boldsymbol{e}_{x_0} + (1 - \bar{\alpha}_t)\, \boldsymbol{e}_{\text{M}}\big)$ [36]. Supervision covers only the masked positions, $\mathcal{L} = \mathbb{E}_{t,q}[\overline{\mathrm{CE}}_x + \lambda \overline{\mathrm{CE}}_A]$, with class weights $w_k \propto n_k^{-1/2}$ so that ubiquitous species do not dominate. At sampling, the expected fraction $p_t = (\bar{\alpha}_{t-1} - \bar{\alpha}_t)/(1 - \bar{\alpha}_t)$ of masked positions is revealed in order of model confidence (Gumbel-perturbed), and because a revealed token is otherwise permanent, the least confident revealed positions are returned to $\textsc{m}$ at a tapered rate, disabled for the final steps so trajectories converge (Supplementary Figure 12d).

**B: marginal transition.** No absorbing state; corruption resamples from the empirical marginal $\boldsymbol{m}$ of the training tokens, $Q_t = \alpha_t I + (1 - \alpha_t)\mathbf{1}\boldsymbol{m}^\top$ [23], so every position always holds a real entity. Reverse steps use the exact posterior, marginalised over the predicted $\boldsymbol{x}_0$,

$$
\begin{aligned}
q(x_{t-1}=k \mid x_t, \hat{\boldsymbol{x}}_0) \propto \big(&\alpha_t \nVdash[x_t=k] + (1 - \alpha_t)m_k\big) \\
&\cdot \big(\bar{\alpha}_{t-1}\, p_\theta(x_0=k) + (1 - \bar{\alpha}_{t-1})m_k\big),
\end{aligned}
\tag{11}
$$

so every token remains revisable and no remasking heuristic is needed. Supervision is an unweighted cross-entropy on $\hat{\boldsymbol{x}}_0$ and $\hat{\boldsymbol{A}}_0$ over all valid positions; a $(1 - \bar{\alpha}_t)$ noise weighting concentrates the gradient where $\boldsymbol{x}_0$ is unrecoverable and was not used, and no class weights are applied to the edges, so the predicted edge probability is calibrated to the data density.

**C: continuous embedding.** Tokens are lifted onto a fixed-radius sphere, $\boldsymbol{z}_0 = \mathrm{Proj}(\sqrt{D}\,\boldsymbol{u}/\|\boldsymbol{u}\|_2)$ with $\boldsymbol{u} = \mathrm{Emb}(\boldsymbol{x}_0)$, and diffused with Gaussian noise jointly with a real-valued relaxation of $\boldsymbol{A}$. The front-end projects $[\boldsymbol{z}_t \| \hat{\boldsymbol{z}} \| \boldsymbol{c}]$ with self-conditioning estimates $(\hat{\boldsymbol{z}}, \hat{\boldsymbol{A}})$ from a preceding no-grad pass. The loss sums an embedding reconstruction, a token cross-entropy after decoding and a positively weighted Bernoulli term on the adjacency; sampling is deterministic DDIM on both streams and tokens are recovered by nearest decode, edges by thresholding.

**VAE reference.** A single-shot graph VAE with the same vocabulary, data and step budget, one draw from the prior and one decode. It is the control for whether a denoising *trajectory*, rather than the model architecture alone or the data, is what produces coherent pathways. Encoder and decoder are tower stacks of the same architecture as the diffusion models; the encoder mean-pools the node states into a 64-dimensional latent $\boldsymbol{z}$, and the decoder maps $\boldsymbol{z}$ and learned per-slot embeddings to node and edge logits for all $N$ slots at once. Four choices make it a fair baseline rather than a collapsed one. (i) Graphs are presented in a canonical order (sorted by token, padding last) instead of a random permutation, because a one-shot decoder compares slot $i$ with slot $i$ and cannot otherwise exceed the per-slot marginal. (ii) The posterior mean passes through a non-affine batch normalisation (BN-VAE), which keeps the latent informative under the KL term (annealed over the first 2,000 steps with free bits of 0.05 nats); its running statistics are recalibrated over the training set after training. (iii) Edge logits receive the type-pair bias $B_{\tau_i \tau_j}$ of the types actually decoded at their endpoints (true types during training, sampled types at generation). (iv) One Bernoulli draw is made per unordered pair, giving a symmetric adjacency, and no edge is drawn at a padding slot. With these choices the held-out node reconstruction loss falls below the token-marginal entropy in diagnostic *E. coli* runs (7.4–7.7 against 8.31 nats); the total training loss nevertheless rises as the KL weight is annealed in (Supplementary Table 2).

## 3.6 Typed connectivity and variable graph size

Left to itself the model must rediscover the type grammar of (1) from co-occurrence statistics over specific entities, which generalises poorly to pairs never co-observed. Types are made explicit at two levels in every arm: a type embedding on the node state (10), with a reserved $\tau = \varnothing$ for “not yet determined” ($\textsc{m} \mapsto \varnothing$ in A; a confidence-gated decode of the noisy code in C), and a zero-initialised pair table $B \in \mathbb{R}^{(T_\tau+1)\times(T_\tau+1)\times 2}$ added to the edge logits, $\ell_{ij} \mathrel{+}= B_{\tau_i\tau_j}$, which learns “these two types never connect” from far fewer examples than the same rule spread over entity embeddings. A hard clamp $\ell_{ij}^{\text{present}} \leftarrow -\infty$ for $(\tau_i, \tau_j) \notin \mathcal{R}$ is available at sampling time but is *not* used for any result here, so type-legal wiring is learned rather than imposed. Second, the padding token enters the loss as an ordinary class weighted at its frequency in the data ($w_{\text{PAD}} = 1$), so that graph size is predicted through the number of non-padding positions, within the 64-node limit. An earlier run with a shared weight $w_{\text{PAD}} = 4$ collapsed the human absorbing-mask model into padding. Typing and supervised padding are the two changes that separate the run reported here from the untyped run of Supplementary Table 3.

**Padding damping during sampling.** Human subgraph sizes are bimodal: 85% reach the 64-node maximum and about 9% contain 1–10 nodes. Under confidence-ranked reveals (variant A) a padding token is frequently the first position revealed, and the model then predicts padding at most remaining positions. For the absorbing-mask model we therefore add $\log s$ to the padding logit at every still-masked position of a graph until that graph holds its first revealed padding token, after which sampling proceeds unchanged. Each graph thus makes one damped decision on whether to be small, and a graph that does become small is completed by the learned cascade. The scale $s$ was chosen per organism by minimising the 1-Wasserstein distance between the generated and training size distributions over a grid of 96 unconditioned samples ($s = 0.03$ for *E. coli*, $s = 0.005$ for human); a constant damping at every step and a damping that relaxed with $t$ fitted the distribution less well. The other variants are sampled without size control.

## 3.7 Conditioning interface

To enable possible future context-dependent generation, the tower includes a context slot $c$ in (10): a per-tissue summary of the gene co-expression graph, pooled over its hub entities in the model’s own entity space and injected once at the front-end through a zero-initialised gate and feature-wise modulation, with conditioning dropout for classifier-free guidance (Supplementary 4). The shared front-end can be used by all three variants. The conditioned models were not evaluated in this study; every reported result sets $c = \varnothing$ and uses experimental transcriptomic evidence only for post-generation assessment.

## 3.8 Graph extraction and data partitioning

We represent each reaction as a node connected associated substrates and products, thereby converting reaction hyperedges into ordinary graph edges. To include distant edges we sample substrate and product molecules such that the initial reaction maintains all main reactants and cofactors but more distant associations can exclude some reactants from the sampled graphs. such that Enzyme classification nodes connect to reaction nodes, and associated genes connect to enzymes. This representation yields a typed graph of genes, enzymes, reactions and metabolites (Fig. 2a). It preserves entity participation but does not, by itself, encode complete reaction stoichiometry or directional biochemical feasibility.

We extract subsystem-restricted $k$-hop neighbourhoods from the metabolic reconstructions. To limit graph size to 64 nodes, a hybrid breadth-first and depth-first traversal gives priority to immediate neighbours before sampling more distant nodes (Supplementary Fig. 4). The original implementation restricts $k$ to odd values in an effort to avoid truncating reaction neighbourhoods; the effectiveness of this heuristic is not independently established. Sampled subgraphs are randomly divided 90:10 into training and held-out sets using seed 0. Because subgraphs originate from the same networks and may share entities and edges, this partition should be interpreted as a held-out-subgraph evaluation, not a pathway-disjoint or independent-network generalisation test.

## 3.9 Training protocol

All configurations were trained for 20,000 optimisation steps (batch size 32, AdamW, learning rate $3 \times 10^{-4}$, weight decay $10^{-2}$, training seed 0) with the same pathway data, vocabulary and backbone (the interleaved graph tower; Supplementary Table 2). We compare the three diffusion variants—absorbing mask, marginal transition and continuous embedding—with the VAE baseline. For each model and organism, 96 graphs were sampled with sampling seed 0 and scored.

## 3.10 Evaluation and benchmarks

We compare generated pathways with (i) rewired versions of generated graphs (shuffled), (ii) size-matched random entity sets and (iii) held-out subgraphs from the reference network. The results are evaluated along two axis. Outcomes include reference-network comparison by calculating edge precision, recall and $F_1$; subsystem purity; degree, density, connectivity and square clustering; nearest-training-graph Jaccard overlap; topological distance of absent-reference links and reaction participation in iML1515. Secondly, pooled and condition-specific co-expression; and CRISPRi perturbation-response similarity are calculated as proxies for biological association of unknown generated pathways. We report scoring coverage because not every sampled graph contains sufficient genes or mapped measurements for every analysis.

Novel-link support is defined through co-expression propagated over generated connections and is compared with random non-edges. For example if an unseen association between a reaction and a molecule is predicted we search for a co-expression link between the closest associated gene of the reaction and the closest associated gene for the molecules. Distal gene exceeding a path length of $k = 2$ are excluded. For large $k$ finding co-expressed genes is trivial and does not imply associations of the analytes. For the same reason, currency metabolites and common cofactors are excluded from both co-expression analyses (support of drawn edges and of novel links): an explicit list of water, protons, $O_2$, $CO_2$, phosphate and diphosphate, ammonia and bicarbonate, $H_2O_2$, nucleoside mono-, di- and triphosphates, NAD(P)(H), $FAD(H_2)$, $FMN(H_2)$, coenzyme A, quinones and quinols, S-adenosylmethionine and S-adenosylhomocysteine, and common inorganic ions, matched by identifier or common name in every compartment (277 Human-GEM tokens; the iML1515 graphs contain only two, dUTP and S-adenosylhomocysteine, because currency metabolites were already omitted when the *E. coli* graphs were built). Excluded entities can be neither the endpoint of a scored link nor an intermediate step of a support route, and are removed from the random non-edge control, so generated links and control are scored on equal terms. Carriers that also act as pathway-specific substrates, such as acetyl-CoA, glutamate, 2-oxoglutarate and glutathione, are retained.

**In-context link prediction for dead-end metabolites.** Dead ends were taken from Human-GEM v1.19.0 (metabolites produced but never consumed, or consumed but never produced; Fig. 2c); dead ends that are themselves currency metabolites or cofactors were excluded. For every training or held-out subgraph containing a dead end (at most 30 per dead end), all edges of the dead end were set to the absorbing mask state while every node and all other edges were kept, and the absorbing-mask model was evaluated once with node noise level $t_{\text{node}} = 0$ and edge noise level $t_{\text{edge}} = 100$; because the two levels are sampled independently during training, this partially masked graph is in-distribution. The edge logits give a probability for every reaction of the subgraph.

Calibration used 3,000 metabolites in 945 held-out subgraphs, each with its edges masked, scored by AUC of the true reactions against the subgraph's other reactions and by top-1 accuracy, overall and for true edges absent from every training graph, with 95% intervals from 1,000 bootstrap resamples of whole subgraphs. Because masking leaves a metabolite's true reactions one participant short, we compared against a degree-deficit baseline (each reaction's Human-GEM degree minus its visible edges, as a fraction of its degree) and repeated the calibration with one real edge deleted from every other reaction of the subgraph, which removes the cue; a variant masking that edge instead was not used because it introduces a second cue (a differing number of masked pairs). For each candidate link (a dead end and a reaction it is not linked to in Human-GEM) we record the mean probability over subgraphs, the number of subgraphs, propagated co-expression support (3 hops, cofactors excluded) and whether the reaction carries the same species in another compartment. Tier 1 requires probability $\geq 0.49$ (the median probability of true edges in the standard calibration), recurrence in at least two subgraphs, and either support above the 95th percentile of two controls (the model's low-probability reactions in the same subgraphs, and random reactions) or the compartment signature. Retrospective validation was not possible: none of the v1.19.0 dead ends is resolved in Human-GEM v2.0.0.

## Data and code availability

*Code is made publicly available at https://github.com/MGuo-Lab/PathwayGraphAssociationDiff. Data is taken from publicly available datasets and can be downloaded from the original source.*

## Author contributions

*L.O.: Conceptualization, Methodology, Software, Data curation, Formal analysis, Investigation, Validation, Visualization, Writing -original draft, Writing -review & editing. C.H. and A.M.: Conceptualization, Writing – review & editing. M.G.: Conceptualization, Funding acquisition, Supervision, Writing – review & editing.*

## Acknoledgement

*The authors acknowledge financial support from the Faculty of Natural, Mathematical & Engineering Sciences (NMES) PhD Scholarship Scheme at King's College London and from Unilever. LO and MG acknowledge the use of the N8 Centre of Excellence in Computationally Intensive Research (N8 CIR) Bede supercomputer and the Isambard-AI supercomputer, part of the UK's AI Research Resource (AIRR), for the project 'The AI Darwinian Laboratory'.*

## References

[1] Ron Caspi, Tomer Altman, Richard Billington, Kate Dreher, Hartmut Foerster, Carol A Fulcher, Timothy A Holland, Ingrid M Keseler, Anamika Kothari, Aya Kubo, et al. The metacyc database of metabolic pathways and enzymes and the biocyc collection of pathway/genome databases. *Nucleic acids research*, 42(D1):D459–D471, 2014.

[2] Jonathan L Robinson, Pınar Kocabaş, Hao Wang, Pierre-Etienne Cholley, Daniel Cook, Avlant Nilsson, Mihail Anton, Raphael Ferreira, Iván Domenzain, Virinchi Billa, et al. An atlas of human metabolism. *Science signaling*, 13(624):eaaz1482, 2020.

[3] Jonathan M Monk, Colton J Lloyd, Elizabeth Brunk, Nathan Mih, Anand Sastry, Zachary King, Rikiya Takeuchi, Wataru Nomura, Zhen Zhang, Hirotada Mori, Adam M Feist, and Bernhard O Palsson. iml1515, a knowledgebase that computes escherichia coli traits. *Nature Biotechnology*, 35(10):904–908, 2017.

[4] Iman Tavassoly, Joseph Goldfarb, and Ravi Iyengar. Systems biology primer: the basic methods and approaches. *Essays in biochemistry*, 62(4):487–500, 2018.

[5] Winston A Haynes, Aurelie Tomczak, and Purvesh Khatri. Gene annotation bias impedes biomedical research. *Scientific reports*, 8(1):1362, 2018.

[6] David Deutscher, Isaac Meilijson, Martin Kupiec, and Eytan Ruppin. Multiple knockout analysis of genetic robustness in the yeast metabolic network. *Nature genetics*, 38(9):993–998, 2006.

[7] Francisco Guil, Raquel García, and José M García. Adding metabolic tasks to human gem models to improve the study of gene targets and their associated toxicities. *Scientific Reports*, 14(1):17265, 2024.

[8] Javier Lopez-Ibañez, Florencio Pazos, and Monica Chagoyen. Predicting biological pathways of chemical compounds with a profile-inspired approach. *BMC bioinformatics*, 22(1):320, 2021.

[9] Guillaume Gricourt, Philippe Meyer, Thomas Duigou, and Jean-Loup Faulon. Artificial intelligence methods and models for retro-biosynthesis: A scoping review. *ACS Synthetic Biology*, 13(8):2276–2294, 2024.

[10] Xiaofan Liu, Yuhuan Tao, Zilin Cai, Pengfei Bao, Hongli Ma, Kexing Li, Mengtao Li, Yunping Zhu, and Zhi John Lu. Pathformer: a biological pathway informed transformer for disease diagnosis and prognosis using multi-omics data. *Bioinformatics*, 40(5):btae316, 2024.

[11] Nurken Berdigaliyev and Mohamad Aljofan. An overview of drug discovery and development. *Future medicinal chemistry*, 12(10):939–947, 2020.

[12] Valeria d'Andrea, Joseph Loscalzo, and Manlio De Domenico. Challenges and opportunities in the network medicine of complex diseases. *Med*, 2025.

[13] Aurora Savino, Paolo Provero, and Valeria Poli. Differential co-expression analyses allow the identification of critical signalling pathways altered during tumour transformation and progression. *International journal of molecular sciences*, 21(24):9461, 2020.

[14] Sebastian MB Nijman. Perturbation-driven entropy as a source of cancer cell heterogeneity. *Trends in Cancer*, 6(6):454–461, 2020.

[15] Bowen Liu, Bharath Ramsundar, Prasad Kawthekar, Jade Shi, Joseph Gomes, Quang Luu Nguyen, Stephen Ho, Jack Sloane, Paul Wender, and Vijay Pande. Retrosynthetic reaction prediction using neural sequence-to-sequence models. *ACS central science*, 3(10):1103–1113, 2017.

[16] Miroslava Cuperlovic-Culf. Machine learning methods for analysis of metabolic data and metabolic pathway modeling. *Metabolites*, 8(1):4, 2018.

[17] Friedrich Hastedt, Rowan M Bailey, Klaus Hellgardt, Sophia N Yaliraki, Ehecatl Antonio del Rio Chanona, and Dongda Zhang. Investigating the reliability and interpretability of machine learning frameworks for chemical retrosynthesis. *Digital Discovery*, 3(6):1194–1212, 2024.

[18] Timothy Brunson, Nasim Sanati, Lisa Matthews, Robin Haw, Deidre Beavers, Solomon Shorser, Cristoffer Sevilla, Guilherme Viteri, Patrick Conley, Karen Rothfels, Henning Hermjakob, Lincoln Stein, Peter D'Eustachio, and Guanming Wu. Illuminating dark proteins using Reactome pathways. *bioRxiv*, 2023. doi: 10.1101/2023.06.05.543335. Preprint.

[19] Mariah V. Salcedo, Nathan Gravel, Abbas Keshavarzi, Liang-Chin Huang, Krzysztof J. Kochut, and Natarajan Kannan. Predicting protein and pathway associations for understudied dark kinases using pattern-constrained knowledge graph embedding. *PeerJ*, 11:e15815, 2023. doi: 10.7717/peerj.15815.

[20] Mengzhou Hu, Sahar Alkhairy, Ingoo Lee, Rudolf T. Pillich, Dylan Fong, Kevin Smith, Robin Bachelder, Trey Ideker, and Dexter Pratt. Evaluation of large language models for discovery of gene set function. *Nature Methods*, 22(1):82–91, 2025. doi: 10.1038/s41592-024-02525-x.

[21] Chuanyuan Wang and Zhi-Ping Liu. Diffusion-based generation of gene regulatory networks from scrna-seq data with dignet. *Genome Research*, 35(2):340–354, 2025.

[22] Jaehyeong Jo, Seul Lee, and Sung Ju Hwang. Score-based generative modeling of graphs via the system of stochastic differential equations. In *International conference on machine learning*, pages 10362–10383. PMLR, 2022.

[23] Clément Vignac, Igor Krawczuk, Antoine Siraudin, Bohan Wang, Volkan Cevher, and Pascal Frossard. Digress: Discrete denoising diffusion for graph generation. In *International Conference on Learning Representations*, 2023.

[24] Cameron R Lamoureux, Katherine T Decker, Anand V Sastry, Kevin Rychel, Ye Gao, John Luke McConn, Daniel C Zielinski, and Bernhard O Palsson. A multi-scale expression and regulation knowledge base for escherichia coli. *Nucleic Acids Research*, 51(19):10176–10193, 2023.

[25] Fredrik Pontén, Karin Jirström, and Matthias Uhlen. The human protein atlas—a tool for pathology. *The Journal of Pathology: A Journal of the Pathological Society of Great Britain and Ireland*, 216(4):387–393, 2008.

[26] Priyanka Raina, Rodrigo Guinea, Kasit Chatsirisupachai, Inês Lopes, Zoya Farooq, Cristina Guinea, Csaba-Attila Solyom, and Joao Pedro de Magalhaes. Genefriends: gene co-expression databases and tools for humans and model organisms. *Nucleic acids research*, 51(D1):D145–D158, 2023.

[27] Rasko Leinonen, Hideaki Sugawara, Martin Shumway, and International Nucleotide Sequence Database Collaboration. The sequence read archive. *Nucleic acids research*, 39(suppl_1):D19–D21, 2010.

[28] Joseph M Replogle, Reuben A Saunders, Angela N Pogson, Jeffrey A Hussmann, Alexander Lenail, Alina Guna, Lauren Mascibroda, Eric J Wagner, Karen Adelman, Gila Lithwick-Yanai, et al. Mapping information-rich genotype-phenotype landscapes with genome-scale perturb-seq. *Cell*, 185(14):2559–2575, 2022.

[29] Ewan Birney, T Daniel Andrews, Paul Bevan, Mario Caccamo, Yuan Chen, Laura Clarke, Guy Coates, James Cuff, Val Curwen, Tim Cutts, et al. An overview of ensembl. *Genome research*, 14(5):925–928, 2004.

[30] Ali Hatamizadeh, Jiaming Song, Guilin Liu, Jan Kautz, and Arash Vahdat. Diffit: Diffusion vision transformers for image generation. In *European Conference on Computer Vision*, pages 37–55. Springer, 2024.

[31] Jonathan Ho, Ajay Jain, and Pieter Abbeel. Denoising diffusion probabilistic models. *Advances in neural information processing systems*, 33:6840–6851, 2020.

[32] Yang Song, Conor Durkan, Iain Murray, and Stefano Ermon. Maximum likelihood training of score-based diffusion models. *Advances in neural information processing systems*, 34:1415–1428, 2021.

[33] Jiaming Song, Chenlin Meng, and Stefano Ermon. Denoising diffusion implicit models. *arXiv preprint arXiv:2010.02502*, 2020.

[34] Subham Sahoo, Marianne Arriola, Yair Schiff, Aaron Gokaslan, Edgar Marroquin, Justin Chiu, Alexander Rush, and Volodymyr Kuleshov. Simple and effective masked diffusion language models. *Advances in Neural Information Processing Systems*, 37:130136–130184, 2024.

[35] Qi Yan, Zhengyang Liang, Yang Song, Renjie Liao, and Lele Wang. Swingnn: Rethinking permutation invariance in diffusion models for graph generation. *arXiv preprint arXiv:2307.01646*, 2023.

[36] Jacob Austin, Daniel D Johnson, Jonathan Ho, Daniel Tarlow, and Rianne van den Berg. Structured denoising diffusion models in discrete state-spaces. In *Advances in Neural Information Processing Systems*, volume 34, pages 17981–17993, 2021.